\documentclass[letterpaper]{article} 
\usepackage{aaai2027}  
\usepackage[hyphens]{url}  
\usepackage{graphicx} 
\usepackage{natbib}  
\usepackage{caption} 
\usepackage{algorithm}
\usepackage{algorithmic}

\usepackage{newfloat}
\usepackage{listings}
\DeclareCaptionStyle{ruled}{labelfont=normalfont,labelsep=colon,strut=off} 
\floatstyle{ruled}
\newfloat{listing}{tb}{lst}{}
\floatname{listing}{Listing}

\usepackage{booktabs}
\usepackage{tabularx}
\usepackage{array}
\usepackage{makecell}
\title{Deer AI: Supporting Invasive Axis Deer Mitigation with Automated Detection from Aerial Videos in Maui County, Hawaii}
\author{
    Adam Hess-Dunlop\textsuperscript{\rm 1}\,
    Ivan Zvonkov\textsuperscript{\rm 2},
    Ana M. Tárano\textsuperscript{\rm 1},
    Mackenzie Latimer\textsuperscript{\rm 3},
    Colton Loque\textsuperscript{\rm 3},
    Molly Wirth\textsuperscript{\rm 3},
    Lance DeSilva\textsuperscript{\rm 3},
    Shay Chan Hodges\textsuperscript{\rm 4},
    Alyssa Whitcraft\textsuperscript{\rm 5},
    Sara Beery\textsuperscript{\rm 6},
    Hannah Kerner\textsuperscript{\rm 1}
}
\affiliations{

    \textsuperscript{\rm 1}Arizona State University\\
    \textsuperscript{\rm 2}NASA Harvest\\
    \textsuperscript{\rm 3}Division of Forestry and Wildlife (DOFAW), Hawaii Department of Land and Natural Resources (DLNR)\\
    \textsuperscript{\rm 4}Read/Write Community, LLC\\
    \textsuperscript{\rm 5}University of Maryland, College Park\\
    \textsuperscript{\rm 6}Massachusetts Institute of Technology \\
    ahessdun@asu.edu, ivan.zvonkov@gmail.com, atarano@asu.edu, beery@mit.edu, hkerner@asu.edu
}

\providecommand{\okina}{`}          
\usepackage{xspace}
\newcommand{\molokai}{Moloka\okina i\xspace}
\newcommand{\lanai}{L\=ana\okina i\xspace}

\newif\ifdraftnotes
\draftnotesfalse   

\ifdraftnotes
  \newcommand{\todo}[1]{\textcolor{red}{\textbf{[TODO: #1]}}}
\else
  \newcommand{\todo}[1]{}
\fi

\begin{document}

\maketitle

\begin{abstract}
Invasive axis deer are one of the greatest threats to natural ecosystems and human livelihoods in Maui County, Hawaii. Evaluation and implementation of management strategies are based on regular surveys to estimate the population of axis deer. Aerial surveys are one of the most common methods for conducting wildlife population estimates, but they require a heavy time investment manual counting during post-survey analysis. Previous studies have demonstrated the use of machine learning to accelerate the analysis of aerial footage for wildlife surveys. However, there are no general-purpose or standard methods, as the problem setting and imaging conditions vary dramatically depending on the region, wildlife, and application context. We developed a machine learning pipeline for automatically detecting and counting axis deer in aerial thermal videos collected across Maui County. We applied user-centric design principles to construct a method and deployment app that fit the needs of local land managers. Evaluated on a held-out test set, our total model-based counts differ from human expert counts by 13.3\%. In deployment tests where annotators used the app to assist manual counting, annotators found that the model detections and counts greatly accelerated their survey analysis. DeerAI is now being used operationally to accelerate aerial deer survey counts. 
\end{abstract}

\vspace{-10pt}
\begin{links}
    \link{Code}{https://github.com/kerner-lab/Maui-Deer-Project}
\end{links}
\vspace{-10pt}

\section{Introduction} \label{introduction}
Invasive axis deer (\textit{Axis axis}) have long been a complex problem on the Hawaiian county of Maui, adversely affecting the environment, agriculture and food security. The first axis deer were brought to Maui in 1868 as a gift to King Kamehameha V. Originating from a region of India with many predators, axis deer evolved to have a high fertility rate \cite{Anderson}. In a region with favorable climate and without natural predators, the population of axis deer has grown to an unsustainable level. Recent reports estimate the population to be about 48,000 across the three populated islands of Maui County (26,330 on Maui, 18,629 on \molokai, and 2,682 on \lanai) \cite{dlnr2026axisdeer}. This number is especially shocking for the small island of \molokai, where deer outnumber people more than 2 to 1. 

Deer consume large amounts of plant matter, resulting in the destruction of many native flora vital to Maui's ecosystem \cite{leopold2017}. Similar to the ecological degradation from non-native ungulates on island ecosystems, this loss of vegetation leads, in turn, to soil erosion, increased flooding, and even reduced water quality and health of coral reefs when heavy rains sweep topsoil into the ocean \cite{coblentz1978effects, asner2004grazing, yocom1967ecology, hess2016tour}. 
In addition to native flora, axis deer also consume agricultural crops, with Maui farmers consistently naming axis deer as a major challenge to their livelihoods \cite{Kahikolu, hess2021modeling}, exacerbating a financial situation that is already very difficult for farmers \cite{swette}. Maui and the rest of Hawaii suffer from a rate of food insecurity above the national average \cite{pirkle}, making the impact of axis deer especially concerning.

The Division of Forestry and Wildlife (DOFAW) in Hawaii's Department of Land and Natural Resources (DLNR) is one of the main organizations in Maui County working to manage the invasive axis deer population. As part of this effort, DLNR conducts semi-regular aerial surveys, collecting thermal video footage using drones and helicopters, which are later analyzed to count deer and estimate populations across different management areas and on each island. This information is crucial to informing the county's mitigation strategy for axis deer, but manually analyzing the videos to find and count deer is extremely time-consuming. Analysts must review hours of video footage, pausing to count deer each time a herd is detected. In some frames, more than 100 deer are visible. This manual time investment limits how often DLNR can participate in direct population management and conduct surveys to update their counts, thereby reducing the responsiveness of mitigation strategies. By using an ML-based object detection pipeline to partially automate counting deer in footage collected from DLNR's aerial surveys, our work aims to significantly reduce the time required to obtain deer counts and increase the rate at which DLNR can conduct surveys and manage population growth.

\begin{figure*}
      \centering    \includegraphics[width=\textwidth,height=0.4\textheight,keepaspectratio]{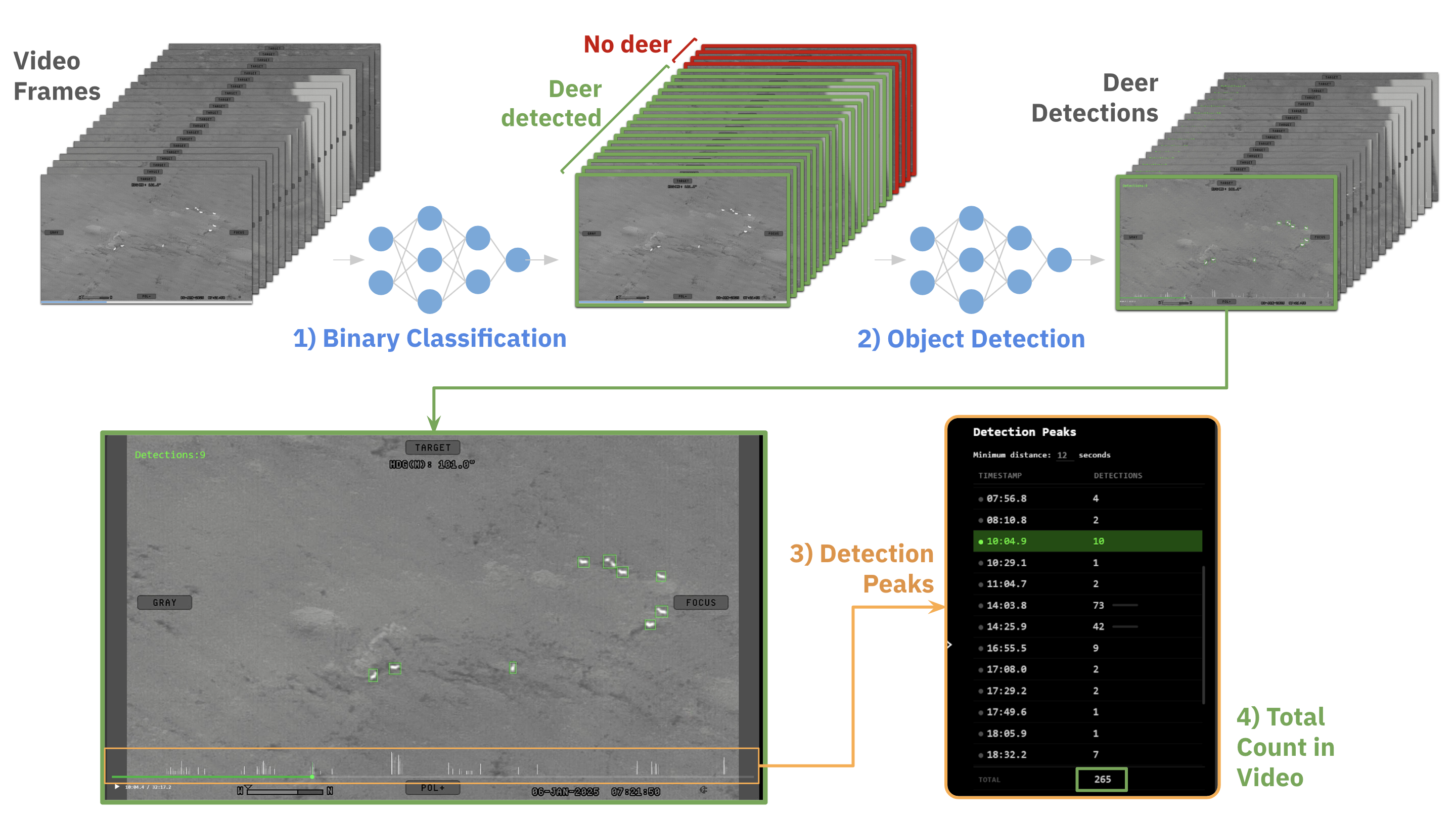}
      \caption{DeerAI Pipeline. Step 1: Input all frames in a given video into a binary classifier built to detect the presence of deer. Step 2: Input frames with deer detected in Step 1 into an object detection model, output annotated frame with deer detections. Step 3: Identify detection peaks and sum the detection peaks to obtain a total estimate of deer in the video. Step 4: Combine the outputs of Steps 2 and 3 into an annotated video designed for human annotators to quickly validate model predictions.}
      \label{fig:pipeline}
\end{figure*}

We applied user-centric design principles to construct a method and deployment app that fit the needs of local land managers, such as low-bandwidth internet and transparent, easily verifiable results (Figure \ref{fig:pipeline}). Our pipeline takes raw aerial thermal videos as input, and outputs 1) an annotated video with bounding-box detections in each frame, and 2) a total count of the deer in the video. Our pipeline has two stages. First, we use a lightweight binary classifier to predict if deer are present in each video frame. If the classifier predicts deer in the frame, the frame is fed to a more complex object detection model, which draws a bounding box and assigns a confidence value between 0 and 1 around each object it identifies as a deer. We then filter out low-confidence predictions to remove potential false positives. Next, we analyze the time series of counts in each video to determine local peaks, allowing us to estimate the size of each detected herd. We then sum these herd sizes to estimate the number of deer in the video. We packaged the pipeline into an executable app that we refer to as DeerAI, which outputs annotated videos and an interactive HTML viewer that enables users to navigate the footage, inspect per-frame detections and counts, and review whole-video population estimates. 

Our automated model counts across all the test set videos differ from the ground truth counts by 13.3\%.
We also evaluated the pipeline and DeerAI app and user interface in a realistic deployment setting with DLNR expert annotators, in which we tested three analysis settings: 1) counting with humans only, 2) counting with DeerAI only, and 3) counting with DeerAI assistance. Annotators found the greatest benefit when using DeerAI as an assistive tool, which allowed them to greatly accelerate counting time by skipping over parts of videos that did not contain deer and adjusting AI-based counts rather than counting from scratch. After initial deployment testing, DLNR is now using the DeerAI app in its survey analyses, which our research team will iteratively improve based on feedback from deployment.

\section{Related Work} \label{related}

\subsection{Wildlife Detection in Aerial and Thermal Imagery}
Automated detection of wildlife in aerial imagery has been studied extensively in prior work. A recent review found that convolutional object detectors---particularly the YOLO and Faster R-CNN families---have become the dominant approach \citep{XU2024103732}. Thermal (infrared) imagery is especially common for aerial mammal surveys, because body heat separates animals from the background under conditions where they would be difficult to resolve in the visible spectrum. Deer and other ungulates are a frequent target: \citet{drones8010002} applied YOLO to hare and roe deer in thermal drone footage, \citet{10.1071/WR20169} benchmarked automated detections against manual detections of rusa deer in thermal imagery, and \citet{haitao2024advancing} adapted Faster R-CNN to thermal drone imagery to monitor wild deer in Nepal's Chitwan National Park. 

Across these studies, thermal detection of deer is clearly feasible, but each approach and model is tuned to the sensor, altitude, and species of a given survey. There is no general-purpose or off-the-shelf detector that transfers across settings without adaptation.
 
\subsection{Class Imbalance in Aerial Survey Data}
A common difficulty in nearly all aerial wildlife surveys is severe class imbalance. The overwhelming majority of frames or image tiles contain no animals, which biases detectors toward the background and makes them prone to mistaking animals for visually similar clutter. Hard negative mining is a common approach to this challenge in wildlife applications. In hard negative mining, model-confusing background examples are deliberately added to the training set, typically in an iterative loop based on observed model behavior. For example, \citet{10.1007/978-3-319-93698-7_6} retrained on newly mined false positives through an automated feedback loop that progressively teaches the model to reject difficult background. Another approach is curriculum-style training: when dealing with heavily imbalanced uncrewed aerial vehicle mammal-detection datasets, \citet{KELLENBERGER2018139} recommended starting with simple data augmentations and then introducing harder examples during training. 

Another common approach is to implement a two-stage detector: one that filters scenes to those containing wildlife, and one that actually detects wildlife. For example, the pipeline in \citet{whale} first determines whether any wildlife is present and only then localizes and counts, thereby limiting the influence of many empty images. Our pipeline combines these ideas: we iteratively mine hard negatives to suppress false positives from warm, deer-shaped background objects, and we implement a lightweight binary classifier that discards frames unlikely to contain deer before the more expensive detection stage.
 
\subsection{From Detections to Population Counts}
Detecting animals is only half of a survey pipeline; the detections must be aggregated into a population estimate. This step is easy to underestimate. The simplest method is to sum per-image detections, but its accuracy degrades when animals crowd together and occlude each other. Density-based regression can improve estimates. For example, \citet{penguins} count tightly huddled penguins from low-resolution aerial images far more accurately with a density-map estimator than with a Faster R-CNN detector. Continuous video footage often presents a challenge because the camera might linger on and pan back across herds, so each animal appears in many consecutive frames. In such settings, naively summing per-frame detections can severely overcount animals. Turning per-frame detections into a per-video total demands an explicit de-duplication step. Prior work has addressed this by tracking unique animals across frames \cite{jintasuttisak2022deep}, but these approaches are computationally intensive and unlikely to perform well in our videos, since even humans cannot always track individuals across frames. 

Instead, we propose a maxima-based counting algorithm that estimates herd counts from the time series of per-frame detections. As the aircraft approaches and passes over a herd, the number of detected deer typically rises to a maximum before decreasing, producing a characteristic peak in the signal. We therefore model the sequence of per-frame counts as a one-dimensional time series and identify herds as prominent local maxima. This is analogous to peak-based event detection methods used in wearable step counting and heart-rate monitoring, where each peak corresponds to a discrete event \citep{wearables2, wearable1}. 

\section{User-Centric Design} \label{setting}

DLNR DOFAW manages invasive species as part of its mission to protect Hawaii's native species and natural resources. A key objective of DOFAW's axis deer management program is to produce timely and accurate population estimates across Maui County to guide decisions, including hunting quotas, targeted removal efforts, and resource allocation. Although surveys follow predefined aerial survey tracks, individual tracks are flown on an ad hoc basis throughout the year to provide updated population estimates for each island. 

DLNR's existing workflow requires 2-3 resource managers to manually review hours of aerial footage, identify herds, independently count deer, reconcile count discrepancies, aggregate herd counts into a final population estimate, and manually record results in a spreadsheet and geodatabase.

We iteratively refined DeerAI with DOFAW through storyboard validation, prototype demonstrations, and feedback sessions. These interactions revealed that the primary challenge was not identifying deer, but efficiently reviewing footage, reaching group agreement on herd counts, and producing population estimates that they could confidently report. Users also emphasized the need to quickly navigate to detected herds, identify which detections contributed to the final population estimate, verify counts without visual overlays obscuring individual deer, and export results directly into their existing spreadsheet-based workflow. These observations motivated the final interface design, including interactive navigation, configurable visualizations, and automated report generation.

The DeerAI system is designed to augment resource managers' existing workflow by enabling users to: 1) Automatically extract deer population estimates from raw aerial survey videos, 2) Quickly review and validate model predictions through visual outputs, and 3) Integrate easily into existing workflows without requiring programming expertise.

\section{Dataset} \label{dataset}

\subsection{Survey Videos}

DLNR collects videos using thermal cameras mounted on helicopters and drones. As co-developers of this project, DLNR shared all videos acquired during their 2024 county-wide survey. This dataset comprises $256$ videos ($127$ on Maui, $124$ on \molokai, and $5$ on \lanai), totaling roughly $50$ hours of footage. Of these, $223$ were captured by drone ($27.2$ hours) and $33$ by helicopter ($22.5$ hours). The drone videos are short (median $6.5$ minutes), whereas helicopter videos are longer and more variable in duration (median $36.9$ minutes, up to $93$ minutes). Videos are named by survey location and referenced to predefined survey transects; for example, ``South Maui 1'' refers to the area of South Maui that is mauka (toward the mountain) of Piilani Hwy, north Kihei to central Kihei. We developed separate pipelines for each modality, and focus this paper on the helicopter modality due to space constraints, since the modeling pipelines are identical.

DLNR conducts helicopter surveys approximately annually, flying along predetermined transect lines spaced $800$ meters apart on all islands in Maui County. Flights typically occur in the morning, between 6-8:30am local time. This provides relatively consistent lighting across videos where deer stand out as bright, warm objects in contrast with the landscape that is still relatively cool from nighttime temperatures. Several factors create a challenging detection setting in the resulting videos. Videos are recorded using a handheld Forward-Looking Infrared (FLIR) Recon V thermal camera (set to the white hot setting). 

The helicopter altitude varies (typically between 400 to 1000 feet during filming). The camera often zooms in and out to obtain the best footage, resulting in wide variations in the apparent size of deer in the video. Due to rapid camera movement, the quality of data can be low enough in places such that even a human annotator can struggle to distinguish between deer and background objects without the context of surrounding frames. The camera will pan back and forth over large herds of deer to make sure that all are included in the video, which can result in the same herd being on screen multiple times. The camera may linger over certain herds for an extended period of time to obtain an optimal shot. Figure \ref{fig:label-examples} shows an example helicopter video frame.

\subsection{Labels}

\paragraph{Video counts}
Each video filmed by DLNR is reviewed by 2-3 annotators who manually determine a total deer count. Annotators watch the video on a shared screen and pause when they spot a deer herd. They manually adjust the video frame to pause when the herd is most clear and entirely visible. Each annotator mentally counts the deer, then share counts with each other. If counts are close, they record an average of the individual counts. If counts are far apart, they recount. For helicopter videos, surveyors record QuickCapture points where deer herds are spotted while flying, so they can accelerate the process of finding herds in the video by going to the video times when the QuickCapture points were recorded. DLNR shared manual counts for 30 helicopter videos (22 on Maui, 3 on \molokai, 5 on \lanai). 
We used these counts to evaluate our detection and counting pipeline. 

\begin{figure}[t]
    \centering
    \includegraphics[width=\linewidth]{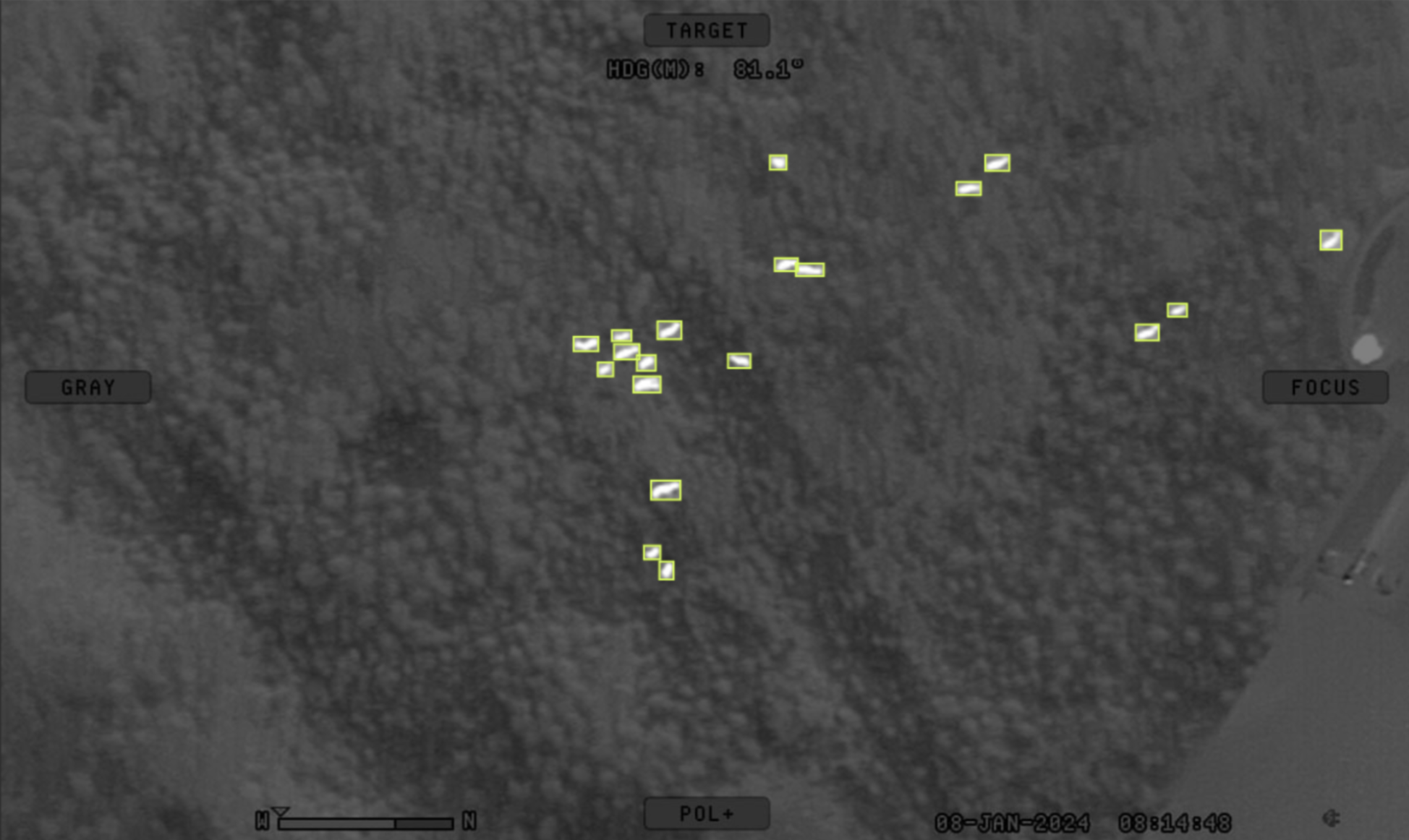}
    \caption{Example frame-level bounding box annotations.}
    \label{fig:label-examples}
\end{figure}

\paragraph{Bounding box annotations}
Since DLNR annotators count deer mentally and only record counts per video, they could not provide counts for individual frames or individual deer. We created bounding box annotations manually so that we could train object detection models. 
To obtain a maximally representative sample of the available aerial survey videos, we selected a frame from each video approximately every 15 seconds for labeling. We sometimes adjusted this rule if we needed more data from a particular region, or if we need more images with or without deer. During model development, we employed hard negative mining to iteratively add examples where the model performed poorly. We iteratively ran our model on unlabeled data and added frames where it made the most mistakes to the training dataset, then retrained the model. If a frame contained deer, we drew bounding boxes around each deer using annotation tools in Roboflow (Figure \ref{fig:label-examples}). This resulted in $2278$ total images ($430$ with deer, $1848$ without deer). 

\subsection{Dataset splits}
\subsubsection{Nominal dataset split}
Each survey video covers a different geographical region of Maui county and is filmed at a different time of the year. We assigned 11 videos to the training set and 9 videos each to the validation and test sets, in a way that balances representation from all geographies and times of year. When forced to choose between geographic representation and seasonal representation, we prioritized spatial representation. We prioritized diversity in the geographic and seasonal distribution of the training data, which is why the training set contains 2 more videos than the validation and test sets. 

The resulting training set contains 1107 labeled frames extracted from the videos in this set, with 124 containing deer and 983 containing no deer. The resulting validation set contains 635 images (165 deer, 470 no deer) and test set contains 536 images (141 deer, 395 no deer). DLNR's primary metric is video-level (survey location-level) counts, not individual frame or herd counts. 

The class imbalance in the training set (10\% images with animals and 90\% images with no animals) is intentional. In almost any wildlife survey, the vast majority of data collected will contain no wildlife. We ensured the training dataset also reflected this sparsity of deer to ensure the resulting model was well-calibrated at inference time.
Early versions of our object detection model had a distribution closer to 15\% images with animals and 85\% images with no animals. However, we found that performance increased when we included more images without animals by iteratively employing hard negative mining and approximating the imbalanced distribution of the survey videos. 

\subsubsection{Regional Splits (Cross-Validation)}
To assess the sensitivity of our pipeline to a single split configuration and region of Maui county, we created a 5-fold geographic split using 17 of the videos in the dataset (Table \ref{tab:cv-results} shows the geographic regions in each split).

\section{Methods} \label{methods}

\subsection{Pipeline}

Our final pipeline for counting the number of deer in a video consists of four parts, visualized in Figure \ref{fig:pipeline}. First, we run each frame through a lightweight binary classifier with two classes, deer or no deer. This is meant to filter out frames with no deer to reduce computational resources and minimize false positives. Second, we apply an object detection model to detect individual deer in a frame and draw bounding boxes around each. Third, we apply a counting algorithm that turns frame-level counts into an estimated count of the total number of deer in a video. Finally, we write a video twin of the original video with bounding box annotations and an overlaid graph of the deer counts per frame, which allows a human annotator to quickly validate the pipeline's predictions.

\subsubsection{Frame-Level Filtering (Binary Classification)}

The initial filtering model is a binary classification model with two classes, deer or no deer. We used YOLO's yolo11n-cls classification model, pretrained on ImageNet, as our backbone architecture \citep{yolo11_ultralytics}. We finetuned this model for 50 epochs on our training dataset; we converted bounding box labels to image-level labels by assigning a positive label if there was at least one bounding box in an image. 

\subsubsection{Deer (Bounding Box) Detection}
We used YOLO's yolo12n object detection model, pretrained on the COCO, as our backbone architecture. We finetuned this model for 300 epochs on our training dataset, observing that 300 epochs was enough for the model to converge without overfitting.
We only applied this model to images where the initial binary filtering model detected the presence of deer.

The most relevant hyperparameter for the yolo12n model is the prediction confidence threshold. Whenever a model detects an object, it assigns a confidence value to its prediction. By increasing the confidence threshold, we can filter out predictions that the model is not confident about. However, if the confidence threshold is raised too high, it will filter out correct detections in addition to false positives. We tested values between 0 and 1.0 in increments of 0.05 and selected $0.35$, which had the best performance on the validation set. 

We also conducted experiments to tune the classification loss (cls) and distributed focal loss (dfl) hyperparameters. Higher cls loss penalizes classification errors more strongly, while higher dfl loss increases the loss contribution from hard-to-classify examples and decreases the contribution from easy examples. However, we found no significant performance difference from different settings so kept the default values. Similarly, we found no significant performance improvement when using custom data augmentation parameters compared to the default values set by YOLO.

\subsubsection{Maxima-Based Counting Algorithm}
Since videos are filmed at 60 frames per second and the footage often pans over the same deer/herds multiple times, adding up the detections in each frame results in deer being counted multiple times, overestimating the actual count. We designed a counting algorithm to mirror the DLNR annotation team's practice of identifying frames that best contain entire herds and counting only those frames. 
We form a time series of the number of detections in each frame, treating frames with no detections as zero. We find local maxima using the \texttt{peakutils} peak-detection library, which returns the indices of frames whose detection count exceeds that of their neighbors. We did not impose a minimum peak height (any isolated detection can form a peak), but do require consecutive peaks to be at least 12 seconds apart, keeping the larger of any two peaks that fall closer than this. This helps mitigate some instances,  where the camera lingers over a particular herd for longer than usual, or pans back over a herd that was already filmed, which would otherwise result in counting a new maximum. The video-level estimate is the sum of the per-frame detection counts at the retained maxima. 

\subsubsection{User-Facing Application} \label{twin} 

We packaged the pipeline into a zip file which can be downloaded on any Windows operating system and setup by running a single Visual Basic file which downloads all required packages. Once setup, the pipeline can be run with no internet connection.  The user must simply specify the video path in the interface and the pipeline will begin detecting deer in the video. Once a video is processed, an HTML file is generated. This HTML file provides an environment for viewing the video twin with detected deer. The HTML file includes bars which highlight the detection peaks and a table summing all detection peaks into a total count. We designed the HTML file with timeline markers, so users could easily navigate between frames or peaks using key commands to aid in the counting procedure.  

\section{Results} \label{results}

\subsection{Evaluation metrics}
Since DLNR is primarily concerned with the per-video and overall survey counts, rather than per-deer detections, our primary metric is the error between our ML pipeline counts and the DLNR annotator counts for each video and across all videos. In subsequent experiments, we report results using the error between predicted and annotator video counts. We did not label all deer instances using bounding box annotations in the validation and test videos, so we cannot report bounding box-level accuracy.

\subsection{Count accuracy}
\subsubsection{Nominal dataset split}
Our pipeline overpredicts deer on average. Compared to the DLNR annotator count of $5482$ deer in the test videos, our pipeline counts $6210$ deer, resulting in an error of $728$ deer ($13.3\%$). However, there is high variability in the per-video counts (Table \ref{tab:counts-by-video}). The mean absolute error over all test videos is $256$ deer ($37.1\%$). The pipeline undercounts for some videos (e.g., by $42\%$ in Kalaupapa on \molokai) and overcounts on others (e.g., by $251\%$ in East Maui on Maui). The low aggregate error is due in part to the cancelation of opposing errors.  These results suggest that the pipeline estimates survey-wide totals reasonably well, but is more variable at the level of individual videos. 

\begin{table}[t]
\centering
\small
\setlength{\tabcolsep}{4pt}
\newcommand{\isle}[1]{\addlinespace[2pt]\multicolumn{4}{@{}l}{\textit{#1}}\\[1pt]}
\begin{tabularx}{\columnwidth}{@{}>{\raggedright\arraybackslash}X r r r@{}}
\toprule
Survey Location & \makecell{DLNR} & \makecell{Deer AI} & \makecell{Count error} \\
\midrule
\isle{Maui}
South Maui 1 & 2{,}469 & 1{,}926 & -543 \\
Hanaula 1 & 340 & 306 & -34 \\
Kanaio/\allowbreak Kahikinui/\allowbreak Kipahulu 2 & 1 & 50 & +49\\
Kanaio/\allowbreak Kahikinui/\allowbreak Kipahulu 4 & 202 & 376 & +174\\
Upcountry Maui 2 & 1{,}146 & 1{,}405 & +259\\
Central Maui Clean-up & 411 & 810 & +399\\
East Maui 1 & 211 & 741 & +530 \\
\isle{Moloka\okina i}
Kalaupapa & 500 & 290 & -210 \\
\isle{L\=ana\okina i}
CGMA Unit 2 & 202 & 306 & +104\\
\midrule
\textbf{Total} & \textbf{5{,}482} & \textbf{6{,}210} & \textbf{+728} (13.3\%)\\
\textbf{Mean absolute error (MAE)} & & & \textbf{256} (37.1\%) \\
\bottomrule
\end{tabularx}
\caption{Per-video deer counts on nominal test set. }
\label{tab:counts-by-video}
\end{table}

\subsubsection{Regional Cross-Validation}
Under spatial leave-one-region-out cross-validation, the pipeline underestimates the total deer population by $2718$ across all $17$ videos, with a mean absolute error of $557$ deer per video. Accuracy varies sharply by region: the model nearly matches the ground-truth total when Central Maui is held out (an aggregate error of only $-49$), but degrades substantially on the West \& South Maui fold ($-1864$), where it severely undercounts a large herd in a South Maui video.
Note that we used a confidence threshold of zero for this experiment to better understand detection rates without any confidence filtering, since the user could dynamically tune confidence in the deployed app.

\begin{table}[t]
\centering
\small
\setlength{\tabcolsep}{3.5pt}
\begin{tabular}{@{}l r r r r r@{}}
\toprule
Held-out region & $n$ & \makecell{DLNR} & \makecell{Deer AI} & \makecell{Count error} & MAE \\
\midrule
Central Maui       & 3 & 3{,}341 & 3{,}292 & -49    & 469 \\
North \& East Maui & 5 & 3{,}148 & 3{,}403 & +255   & 587 \\
West \& South Maui & 4 & 5{,}697 & 3{,}833 & -1{,}864 & 1{,}002 \\
\molokai    & 3 & 1{,}502 & 838     & -664   & 239 \\
\lanai     & 2 & 1{,}304 & 908     & -396   & 198 \\
\midrule
\textbf{Overall}   & \textbf{17} & \textbf{14{,}992} & \textbf{12{,}274} & \textbf{-2{,}718} & \textbf{557} \\
\bottomrule
\end{tabular}
\caption{Spatial leave-one-region-out cross-validation. $n$ is the number of videos in the held-out fold; MAE is the per-video mean absolute error. Overall metrics are computed across all 17 videos, not fold averages.}
\label{tab:cv-results}
\end{table}

\subsection{Simulated deployment testing}
We evaluated DeerAI's readiness for DLNR's counting operations. We randomly selected two drone videos from their 2026 survey: three annotators counted using their standard procedure, and we ran the DeerAI pipeline in parallel. Annotators counted $22$ and $112$ deer in each video, while DeerAI counted $17$ and $73$, under-counting by $5$ ($22.7\%$) and $39$ ($34.8\%$) respectively (on par or better than what we would expect from the test set results). DLNR also evaluated a semi-automated counting strategy, using DeerAI as a guide for their counts -- instead of watching the original video, they watched the DeerAI video with bounding boxes, total counts, and the count timeline overlaid. DLNR was extremely enthusiastic about this approach and felt that it would greatly accelerate (and ease) their existing pipeline by allowing them to more quickly find frames with deer, keep track of counts with bounding boxes instead of memory, and adjust automated counts rather than counting from scratch (e.g., add or subtract the observed omission or comission errors).

\paragraph{Early deployment and continued co-development} 
DLNR is now using the DeerAI app to accelerate counts in their 2026 survey. The primary feedback from early deployment was that DeerAI is particularly useful for quickly jumping to video segments containing deer herds, but there have been some issues in the user experience with file naming and incorrect video selection. We are continuing to improve both the user experience and the accuracy of the DeerAI app, for example, by allowing annotators to edit bounding boxes and preserve them for model improvement. 

\subsection{Limitations}

Our DeerAI counts are within $13.3\%$ on average across our test set of 9 survey videos, but there are both under- and overcounts on individual videos. Undercounting occurs when deer are occluded by vegetation, blurred by rapid camera motion, or too distant to identify confidently. The latter two could be reduced in future surveys through image stabilization and more deliberate zooming, but occlusion is largely unavoidable and is a well-documented challenge in aerial wildlife detection \citep{koala}. Overcounting occurs when the camera repeatedly pans over the same herd, or when visually similar animals, such as goats, are misclassified as deer. We attempted to reduce such false positives by adding non-deer animal examples, but were unsuccessful, and will likely need more examples and/or more targeted bias mitigation strategies to address this in future work. 

The authors are committed to open and reproducible research, and to protecting privacy in the Maui county community. Our video footage includes aerial views of private property and thus is not open access by default. Researchers who wish to access the dataset should contact the authors, who will determine preprocessing needed prior to sharing.

\section{Conclusion}
\label{sec:conclusion}

This paper presents our DeerAI pipeline for automatically counting invasive axis deer in thermal videos used for aerial surveys in Maui County, Hawaii. Our pipeline combines frame-level filtering, object detection, and a maxima-based counting algorithm to mitigate overcounting due to repeated observations of the same individuals and herds. Evaluated on held-out test videos, DeerAI estimates survey-wide counts within $13\%$ of expert manual counts, although per-video accuracy is more variable. We designed DeerAI to work alongside expert annotators rather than replace them: its annotated video twin lets DLNR staff verify and adjust automated counts instead of counting from scratch, a semi-automated workflow they have begun using in their 2026 survey and expect to substantially accelerate and ease their existing process. Our experience suggests that pairing a lightweight detection pipeline with human-in-the-loop review is a practical path to deploying AI methods for invasive species monitoring, where site-, species-, and sensor-specific challenges make full automation a distant (and perhaps unnecessary) goal, and expert verifiability facilitates adoption and trust.

\section{Acknowledgments}
\label{sec:acks}

This project was funded by the NASA Acres consortium (Grant \#80NSSC23M0034, ``NASA ACRES: Climate-Resilient Ecosystems for US Agriculture'').

\bibliography{deerai}

@inproceedings{jintasuttisak2022deep,
  title={Deep learning based animal detection and tracking in drone video footage},
  author={Jintasuttisak, Thani and Leonce, Andrew and Sher Shah, Moayyed and Khafaga, Tamer and Simkins, Greg and Edirisinghe, Eran},
  booktitle={Proceedings of the 8th International Conference on Computing and Artificial Intelligence},
  pages={425--431},
  year={2022}
}

@article{leopold2017,
author = {Leopold, Christina and Hess, Steven},
year = {2017},
month = {01},
pages = {161},
title = {Conversion of native terrestrial ecosystems in Hawai‘i to novel grazing systems: A review},
volume = {19},
journal = {Biological Invasions},
doi = {10.1007/s10530-016-1270-7}
}

@article{coblentz1978effects,
  title={The effects of feral goats (Capra hircus) on island ecosystems},
  author={Coblentz, Bruce E},
  journal={Biological Conservation},
  volume={13},
  number={4},
  pages={279--286},
  year={1978},
  publisher={Elsevier}
}

@article{asner2004grazing,
  title={Grazing systems, ecosystem responses, and global change},
  author={Asner, Gregory P and Elmore, Andrew J and Olander, Lydia P and Martin, Roberta E and Harris, A Thomas},
  journal={Annu. Rev. Environ. Resour.},
  volume={29},
  number={1},
  pages={261--299},
  year={2004},
  publisher={Annual Reviews}
}

@article{yocom1967ecology,
  title={Ecology of feral goats in Haleakala National Park, Maui, Hawaii},
  author={Yocom, Charles F},
  journal={American Midland Naturalist},
  pages={418--451},
  year={1967},
  publisher={JSTOR}
}

@article{hess2016tour,
  title={A tour de force by Hawaii’s invasive mammals: establishment, takeover, and ecosystem restoration through eradication},
  author={Hess, Steven C},
  journal={Mammal Study},
  volume={41},
  number={2},
  pages={47--60},
  year={2016},
  publisher={BioOne}
}

@article{hess2021modeling,
  title={Modeling Scenarios for the Management of Axis Deer in Hawai ‘i1},
  author={Hess, Steven C and Judge, Seth W},
  journal={Pacific Science},
  volume={75},
  number={4},
  pages={561--573},
  year={2021},
  publisher={BioOne}
}

@ARTICLE{wearable1,
  author={Alinia, Parastoo and Fallahzadeh, Ramin and Connolly, Christopher P. and Ghasemzadeh, Hassan},
  journal={IEEE Sensors Journal}, 
  title={ParaLabel: Autonomous Parameter Learning for Cross-Domain Step Counting in Wearable Sensors}, 
  year={2020},
  volume={20},
  number={23},
  pages={13867-13879},
  doi={10.1109/JSEN.2020.3009231}}

@article{wearables2,
  title={Multiple physiological signals fusion techniques for improving heartbeat detection: A review},
  author={Tejedor, Javier and Garc{\'\i}a, Constantino A and M{\'a}rquez, David G and Raya, Rafael and Otero, Abraham},
  journal={Sensors},
  volume={19},
  number={21},
  pages={4708},
  year={2019},
  publisher={MDPI}
}

@misc{dlnr2026axisdeer,
  author       = {{Hawai`i Department of Land and Natural Resources, Division of Forestry and Wildlife}},
  title        = {Axis Deer Impact Survey for {Maui}, {Moloka`i}, {L\=ana`i}},
  howpublished = {News Release NR26-66, State of Hawai`i, Department of Land and Natural Resources},
  year         = {2026},
  month        = may,
  day          = {21},
  url          = {https://dlnr.hawaii.gov/blog/2026/05/21/nr26-66/},
  note         = {Accessed: 2026-07-31}
}

@phdthesis{Anderson,  
    author={Anderson,Steven B.},
    year={2003},
    title={Introduced axis deer (Axis axis) on Maui, Hawaii: History, current status, home range, grouping patterns, and a species account},
    journal={ProQuest Dissertations and Theses},
    pages={137},
    note={Copyright - Database copyright ProQuest LLC; ProQuest does not claim copyright in the individual underlying works; Last updated - 2023-03-03},
    isbn={978-0-496-45031-2},
    language={English},
    url={https://login.ezproxy1.lib.asu.edu/login?url=https://www.proquest.com/dissertations-theses/introduced-axis-deer-i-on-maui-hawaii-history/docview/305344750/se-2},
}

@article{Kahikolu,
 author  = {Brian Perry},
 title   = {Kahikolu Project on Maui targets axis deer and widespread environmental impacts},
 journal = {Maui Now},
 url     = {https://mauinow.com/2024/06/29/kahikolu-project-targets-axis-deer-and-widespread-environmental-impacts/},
 year = {2024}
}

@MASTERSTHESIS{swette,
author = {Swette Center for Sustainable Food Systems},
title = {Axis Deer Impacts in
Maui County},
school = {Arizona State University},
year = {2024},
}

@techreport{pirkle,
 author = {Catherine M. Pirkle},
 title = {The State of Food Insecurity in Hawai'i 2024-2025},
 year = {2025},
 institution = {Hawai‘i Foodbank, Hawai‘i Foodbank Kaua‘i, Maui Food Bank, The Food Basket}, 
 source = {https://mauifoodbank.org/wp-content/uploads/2025/12/HawaiiFoodbank_FoodInsecurityReport_2025-25.pdf}
 }

@Article{drones8010002,
AUTHOR = {Povlsen, Peter and Bruhn, Dan and Durdevic, Petar and Arroyo, Daniel Ortiz and Pertoldi, Cino},
TITLE = {Using YOLO Object Detection to Identify Hare and Roe Deer in Thermal Aerial Video Footage—Possible Future Applications in Real-Time Automatic Drone Surveillance and Wildlife Monitoring},
JOURNAL = {Drones},
VOLUME = {8},
YEAR = {2024},
NUMBER = {1},
ARTICLE-NUMBER = {2},
URL = {https://www.mdpi.com/2504-446X/8/1/2},
ISSN = {2504-446X},
DOI = {10.3390/drones8010002}
}

@article{10.1071/WR20169,
    author = {Sudholz, Ashlee and Denman, Simon and Pople, Anthony and Brennan, Michael and Amos, Matt and Hamilton, Grant},
    title = {A comparison of manual and automated detection of rusa deer (Rusa timorensis) from RPAS-derived thermal imagery},
    journal = {Wildlife Research},
    volume = {49},
    number = {1},
    pages = {46-53},
    year = {2021},
    month = {08},
    issn = {1035-3712},
    doi = {10.1071/WR20169},
    url = {https://doi.org/10.1071/WR20169},
    eprint = {https://connectsci.au/wr/article-pdf/49/1/46/253717/wr20169.pdf},
}

@article{haitao2024advancing, 
    author = {Lyu, Haitao and Qiu, Fang and An, Li and Stow, Douglas and Lewision, Rebecca and Bohnett, Eve}, date = {2024/08/13}, 
    doi = {10.1007/s11220-024-00496-z}, 
    id = {Lyu2024}, 
    isbn = {1557-2072}, 
    journal = {Sensing and Imaging}, 
    number = {1}, 
    pages = {50}, 
    title = {Advancing Wild Deer Monitoring Through UAV Thermal Imaging and Modified Faster RCNN: A Case Study in Nepal's Chitwan National Park}, 
    url = {https://doi.org/10.1007/s11220-024-00496-z}, volume = {25}, 
    year = {2024}}

@article{XU2024103732,
    title = {A review of deep learning techniques for detecting animals in aerial and satellite images},
    journal = {International Journal of Applied Earth Observation and Geoinformation},
    volume = {128},
    pages = {103732},
    year = {2024},
    issn = {1569-8432},
    doi = {https://doi.org/10.1016/j.jag.2024.103732},
    url = {https://www.sciencedirect.com/science/article/pii/S1569843224000864},
    author = {Zeyu Xu and Tiejun Wang and Andrew K. Skidmore and Richard Lamprey},
}

@InProceedings{10.1007/978-3-319-93698-7_6,
    author="Bowley, Connor
    and Mattingly, Marshall
    and Barnas, Andrew
    and Ellis-Felege, Susan
    and Desell, Travis",
    editor="Shi, Yong
    and Fu, Haohuan
    and Tian, Yingjie
    and Krzhizhanovskaya, Valeria V.
    and Lees, Michael Harold
    and Dongarra, Jack
    and Sloot, Peter M. A.",
    title="Detecting Wildlife in Unmanned Aerial Systems Imagery Using Convolutional Neural Networks Trained with an Automated Feedback Loop",
    booktitle="Computational Science -- ICCS 2018",
    year="2018",
    publisher="Springer International Publishing",
    address="Cham",
    pages="69--82",
    isbn="978-3-319-93698-7"
}

@article{KELLENBERGER2018139,
title = {Detecting mammals in UAV images: Best practices to address a substantially imbalanced dataset with deep learning},
journal = {Remote Sensing of Environment},
volume = {216},
pages = {139-153},
year = {2018},
issn = {0034-4257},
doi = {https://doi.org/10.1016/j.rse.2018.06.028},
url = {https://www.sciencedirect.com/science/article/pii/S0034425718303067},
author = {Benjamin Kellenberger and Diego Marcos and Devis Tuia},
}

@article{whale,
	author = {Guirado, Emilio and Tabik, Siham and Rivas, Marga L. and Alcaraz-Segura, Domingo and Herrera, Francisco},
	date = {2019/10/03},
	doi = {10.1038/s41598-019-50795-9},
	id = {Guirado2019},
	isbn = {2045-2322},
	journal = {Scientific Reports},
	number = {1},
	pages = {14259},
	title = {Whale counting in satellite and aerial images with deep learning},
	url = {https://doi.org/10.1038/s41598-019-50795-9},
	volume = {9},
	year = {2019}}

@article{koala,
author = {Al-Shimaysawee, Laith and Finn, R. and Weber, Delene and Schebella, Morgan and Brinkworth, Russell},
year = {2024},
month = {10},
pages = {7048},
title = {Evaluation of Automated Object-Detection Algorithms for Koala Detection in Infrared Aerial Imagery},
volume = {24},
journal = {Sensors},
doi = {10.3390/s24217048}
}

@software{yolo11_ultralytics,
  author = {Glenn Jocher and Jing Qiu},
  title = {Ultralytics YOLO11},
  version = {11.0.0},
  year = {2024},
  url = {https://github.com/ultralytics/ultralytics},
  orcid = {0000-0001-5950-6979, 0000-0003-3783-7069},
  license = {AGPL-3.0}
}

@article{penguins,
author = {Qian, Yifei and Humphries, Grant R. W. and Trathan, Philip N. and Lowther, Andrew and Donovan, Carl R.},
title = {Counting animals in aerial images with a density map estimation model},
journal = {Ecology and Evolution},
volume = {13},
number = {4},
pages = {e9903},
doi = {https://doi.org/10.1002/ece3.9903},
url = {https://onlinelibrary.wiley.com/doi/abs/10.1002/ece3.9903},
eprint = {https://onlinelibrary.wiley.com/doi/pdf/10.1002/ece3.9903},
note = {e9903 ECE-2022-09-01381.R2},
year = {2023}
}

\end{document}